%% file: version.tex
\documentclass[runningheads]{llncs}

\usepackage[T1]{fontenc}
\usepackage{newtxtext}
\usepackage[varvw]{newtxmath}
\usepackage{graphicx}
\usepackage{amsmath}
\usepackage{booktabs}
\usepackage{array}
\usepackage{makecell}
\usepackage{microtype}
\usepackage{url}
\usepackage{placeins}
\usepackage{comment}
\title{Density Gradient-Guided Clustering (DGGC):
Learning Reusable Neural Potentials for Mode Seeking
in High Dimensions}
\titlerunning{Density Gradient-Guided Clustering}

\author{Khadidja Wissal Baki \and
Guénaël Cabanes \and
Parisa Rastin \and
Yannick Toussaint}

\authorrunning{K. W. Baki et al.}

\institute{University of Lorraine, LORIA, Nancy, France}
\begin{document}

\maketitle

\input{abstract}

\input{intro2}
\section{Related Work}
\label{sec:related_work}

\paragraph{Density-based mode seeking.}
Mean Shift \cite{comaniciu2002mean} and DENCLUE
\cite{hinneburg1998efficient} identify modes through
kernel density estimation, with bandwidth-dependent
modal structure.
Quickshift++ \cite{jiang2018quickshift} identifies
high-density cores, while TANGO \cite{ma2025tango}
combines nonlocal mode seeking with graph-cut
optimization.
DGGC instead learns a parametric density potential.

\paragraph{Direct density-gradient estimation.}
LSLDG \cite{sasaki2014clustering} estimates score
components separately using basis functions and
least-squares optimization. Both fixed-basis LSLDG
and DGGC evaluate scores without revisiting the
training samples, but DGGC derives its score from
a scalar potential that also controls adaptive ascent.
\paragraph{Contrastive density and score learning.}
NCE \cite{gutmann2010noise} estimates density ratios
through discrimination, while score matching
\cite{hyvarinen2005estimation} and denoising score
matching \cite{vincent2011connection} estimate density
gradients, also exploited in generative models
\cite{song2019generative}.
DGGC uses a reference-corrected contrastive potential
for modal transport.

\paragraph{Deep clustering.}
DEC \cite{xie2016dec}, IDEC \cite{guo2017idec},
and DeepCluster \cite{caron2018deepcluster}
couple representation learning and clustering.
SHADE \cite{beer2024shade} incorporates density
connectivity, while MS-Net \cite{zhang2025msnet}
integrates mean-shift principles into neural learning.
DGGC instead learns reusable density geometry
directly in the input feature space.

\input{method2}
\input{DGGC_experiments_Learn_Transport_Reuse_Understand}
\section{Conclusion}
DGGC learns a reusable neural potential for modal clustering.
Controlled experiments show that global score accuracy alone does not ensure basin recovery, highlighting the importance of cluster-separating directions.
The learned potential and representatives enable out-of-sample clustering without refitting.
Future work will explore adaptive references and more complex modal geometries.

\FloatBarrier
\bibliographystyle{splncs04}
\bibliography{references}
\end{document}

%% file: abstract.tex
\begin{abstract}
Mode-seeking clustering identifies clusters by following
density gradients toward local density maxima.
However, estimating these gradients becomes challenging
in high-dimensional spaces, and accurate gradient
estimation does not necessarily ensure reliable cluster
recovery.
We introduce Density Gradient-Guided Clustering (DGGC),
a neural clustering method that reconstructs a scalar
log-density potential through contrastive density-ratio
estimation against a Gaussian reference distribution.
The resulting conservative score field enables adaptive
mode seeking without prescribing the number of clusters.
Once trained, DGGC assigns new observations to existing
clusters without retraining or accessing the training data.
Extensive experiments on synthetic and real-world datasets
demonstrate the effectiveness of DGGC, with improved
basin recovery and lower computational costs than
classical density-gradient estimators in controlled
comparisons.
Our geometric analysis reveals that low global score
errors can conceal substantial errors along directions
relevant to cluster separation, highlighting the
importance of directional accuracy for modal clustering.

\keywords{Density-based clustering \and Mode seeking
\and Density-ratio estimation \and Attraction basins
\and High-dimensional data}
\end{abstract}

%% file: intro2.tex
\section{Introduction}
\label{sec:introduction}

Modal clustering defines clusters as the attraction
basins of density modes \cite{chacon2015population}.
Rather than prescribing the number of clusters,
it seeks to recover both cluster assignments and
their number from the geometry of the underlying
density.

Recovering this geometry from finite observations
remains challenging, particularly as dimensionality
increases. Mean Shift \cite{comaniciu2002mean} and
DENCLUE \cite{hinneburg1998efficient} identify density
modes through kernel-based estimation, while LSLDG
\cite{sasaki2014clustering} directly estimates the
log-density gradient, or \emph{score}.
Quickshift++ \cite{jiang2018quickshift} instead
identifies high-density cluster cores.

Two challenges arise in gradient-based modal
clustering. First, accurate score estimation does
not necessarily translate into accurate basin
recovery. Large estimation errors may leave the
destination of a trajectory unchanged, whereas
small errors near basin boundaries may alter
cluster assignments. Second, sample-based density
estimators require repeated access to training
observations during mode seeking, making their
evaluation costly when clustering new data.

These challenges motivate three questions:
\textit{What determines basin recovery in high
dimensions? Under which conditions can clusters
be reliably recovered? How accurately and
efficiently can the learned model be reused?}

To address these questions, we propose
\emph{Density Gradient-Guided Clustering (DGGC)},
a neural modal clustering framework that learns
a scalar density potential through noise-contrastive
estimation \cite{gutmann2010noise}.
The potential combines a learned density-ratio
correction with an analytical Gaussian reference.
Its gradient defines a conservative score field,
while its value provides an objective for adaptive
gradient transport.

\begin{figure}[!t]
    \centering
    \includegraphics[width=\linewidth]
    {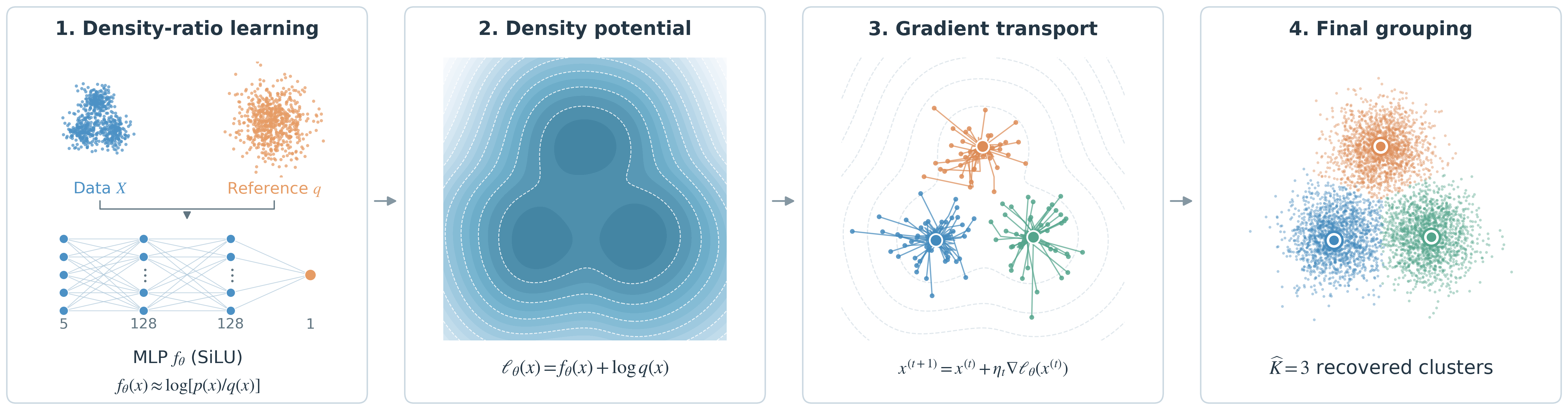}
    \caption{Overview of DGGC: contrastive
    density-ratio learning, reference-corrected
    potential construction, adaptive gradient
    transport, and endpoint grouping.}
    \label{fig:dggc}
\end{figure}

As illustrated in Fig.~\ref{fig:dggc}, observations
follow the learned score field toward stationary
regions, and clusters are obtained by grouping
their terminal positions without prescribing
the number of clusters.
Once fitted, the potential can be evaluated on
unseen observations without retraining or accessing
the original training data.

Our contributions are threefold:

\begin{itemize}

\item \textbf{Neural potential-based modal clustering.}
A reference-corrected neural potential jointly
defines a conservative score field and controls
adaptive gradient transport.

\item \textbf{Geometric fidelity.}
Controlled experiments reveal a discrepancy
between global score accuracy and basin recovery
as ambient dimensionality increases, highlighting
the role of cluster-separating directions.

\item \textbf{Reusable modal clustering.}
We characterize out-of-sample clustering using
a fixed potential and learned representatives,
its dependence on training sample size and
dimension, and the computational cost of reuse.

\end{itemize}

%% file: method2.tex
\section{Proposed Method}
\label{sec:method}

DGGC learns a density potential, transports
observations along its gradient, and recovers
clusters by grouping their endpoints
(Fig.~\ref{fig:dggc}).

\subsection{Problem Formulation}

Let $X=\{x_i\}_{i=1}^{n}\subset\mathbb R^d$
be observations drawn from an unknown smooth
and strictly positive density $p$.
We define the score as
\begin{equation}
    s^*(x)=\nabla\log p(x).
\end{equation}
Since $\nabla\log p(x)=\nabla p(x)/p(x)$,
the score and density gradient define the same
attraction basins up to time reparameterization,
whenever the corresponding limits exist.

For the dynamics
$\dot{\phi}_t(x)=s^*(\phi_t(x))$,
with $\phi_0(x)=x$, the attraction basin
of a density mode $m_k^*$ is
\begin{equation}
    \mathcal B_k^*
    =
    \left\{
        x:\lim_{t\rightarrow\infty}
        \phi_t(x)=m_k^*
    \right\}.
    \label{eq:true_basin}
\end{equation}
Modal clustering aims to recover these basins
from finite observations.

\subsection{Density Potential Learning}
\label{sec:potential_learning}

\paragraph{Reference distribution.}
We define a Gaussian reference
\begin{equation}
    q(x)=\mathcal N(x;\hat\mu,\hat\Sigma),
    \qquad
    \hat\Sigma=
    \alpha^2\operatorname{diag}
    (\tilde{\sigma}_1^2,\ldots,\tilde{\sigma}_d^2),
\end{equation}
where $\hat\mu$ is the empirical mean,
$\tilde{\sigma}_j=\max(\hat{\sigma}_j,\epsilon)$,
and $\hat{\sigma}_j$ is the empirical standard
deviation of feature $j$.
The factor $\alpha\geq1$ controls reference
dispersion, while $\epsilon>0$ ensures numerical
stability.

\paragraph{Learning the correction.}
A neural network $f_\theta:\mathbb R^d
\rightarrow\mathbb R$ distinguishes observed
data from reference samples by minimizing
\begin{equation}
\begin{aligned}
    \mathcal L(\theta)
    ={}&
    -\frac{1}{2}\mathbb E_{x\sim p}
    [\log\sigma(f_\theta(x))]\\
    &-\frac{1}{2}\mathbb E_{\tilde{x}\sim q}
    [\log(1-\sigma(f_\theta(\tilde{x})))],
\end{aligned}
\label{eq:nce}
\end{equation}
where $\sigma$ is the sigmoid function.
We use equally sized sets of observed and
reference samples, regenerating reference
samples at each epoch.

Under equal class priors, noise-contrastive
estimation \cite{gutmann2010noise} gives
the population-optimal logit
\begin{equation}
    f^*(x)=\log\frac{p(x)}{q(x)}.
    \label{eq:optimal_ratio}
\end{equation}

\paragraph{Density potential and score.}
We reconstruct the density potential as
\begin{equation}
    \ell_\theta(x)=f_\theta(x)+\log q(x),
    \label{eq:learned_potential}
\end{equation}
which equals $\log p(x)$ at the population
optimum. Its gradient is
\begin{equation}
    s_\theta(x)
    =
    \nabla f_\theta(x)
    -
    \hat\Sigma^{-1}(x-\hat\mu).
    \label{eq:potential_score}
\end{equation}

The learned correction and analytical
reference score jointly define a conservative
field without explicit density normalization.
For a fixed finite SiLU MLP, $f_\theta(x)$
grows at most linearly, whereas $\log q(x)$
decreases quadratically at infinity.
Thus, $\ell_\theta(x)\to-\infty$ as
$\|x\|\to\infty$, ensuring bounded trajectories
with non-decreasing potential.

Moreover,
\begin{equation}
    s_\theta(x)-s^*(x)
    =
    \nabla\big(f_\theta(x)-f^*(x)\big).
    \label{eq:score_identity}
\end{equation}
Accurate density-ratio estimation therefore
does not necessarily imply accurate score
estimation. Although the reference cancels
at the population optimum, its choice can
influence the learned potential in practice
(Section~\ref{sec:ablation}).

\subsection{Adaptive Gradient Transport}
\label{sec:gradient_transport}

After training, the potential remains fixed.
Observations follow its gradient:
\begin{equation}
    x_i^{(t+1)}
    =
    x_i^{(t)}
    +
    \eta_i^{(t)}s_\theta(x_i^{(t)}),
    \qquad x_i^{(0)}=x_i.
    \label{eq:ascent}
\end{equation}

For the continuous dynamics
$\dot{x}(t)=s_\theta(x(t))$,
\begin{equation}
    \frac{d}{dt}\ell_\theta(x(t))
    =
    \|s_\theta(x(t))\|_2^2\geq0,
\end{equation}
which ensures ascent along the learned potential
and excludes non-stationary periodic orbits.

\paragraph{Adaptive step size.}
Armijo backtracking accepts updates satisfying
\begin{equation}
    \ell_\theta(x+\eta s_\theta(x))
    \geq
    \ell_\theta(x)+c\eta\|s_\theta(x)\|_2^2,
    \label{eq:armijo}
\end{equation}
where $c\in(0,1)$.
Starting from $\eta_0>0$, the step size is reduced
by $\beta\in(0,1)$ until acceptance or the
backtracking limit is reached.

\paragraph{Stopping criterion.}
Transport stops when an accepted update satisfies
both $\|x_i^{(t+1)}-x_i^{(t)}\|_2\leq\tau_x$
and $\|s_\theta(x_i^{(t)})\|_2\leq\tau_g$,
after $T_{\max}$ iterations, or when no acceptable
step is found.
We denote the terminal position by $z_i$.

\subsection{Endpoint Grouping}
\label{sec:endpoint_grouping}

Let $\mathcal M$ be an initially empty set
of cluster representatives.
Each finite endpoint $z_i$ is compared with
its nearest existing representative
$m_{k^*}\in\mathcal M$.

If
\begin{equation}
    \|z_i-m_{k^*}\|_2\leq\tau_m,
    \label{eq:mode_merge}
\end{equation}
the observation is assigned to cluster $k^*$.
Otherwise, or when $\mathcal M$ is empty,
$z_i$ becomes a new representative.

Representatives remain fixed and non-finite
endpoints remain unassigned.
The number of clusters is inferred as
$\widehat K=|\mathcal M|$.
Grouping depends on $\tau_m$ and may be
sensitive to endpoint processing order.
New observations can be transported without
retraining and assigned using the existing
representatives.

%% file: DGGC_experiments_Learn_Transport_Reuse_Understand.tex
\section{Experimental Evaluation}
\label{sec:experiments}
We investigate (1) geometric fidelity, (2) clustering performance, and (3) model reuse and its computational cost.

\subsection{Experimental Setup}
\label{sec:experimental_setup}

\paragraph{Baselines.} Native clustering is compared with Gaussian Mean Shift \cite{comaniciu2002mean}, LSLDG \cite{sasaki2014clustering} and SHADE \cite{beer2024shade}; score comparisons use Gaussian kernel density estimation (KDE) and LSLDG. Mean Shift/KDE select bandwidths $0.1,0.15,\ldots,2$ by five-fold likelihood cross-validation. LSLDG uses 100 random centers and five-fold least-squares cross-validation (ten log-spaced bandwidth factors in $[0.1,10]$ scaling median absolute pairwise differences; regularizers in $[0.01,10]$). SHADE selects by DISCO \cite{beer2025disco} (neighborhood 5; minimum points $\{3,5,10,15,20\}$, embedding dimensions $\{2,3,5\}$, batch sizes $\{250,500\}$; 100 clustering epochs).

\paragraph{DGGC.} A scalar MLP (two 128-unit SiLU hidden layers) is trained for 500 epochs with Adam ($10^{-3}$, no weight decay), resampling equally many reference points each epoch. We set $\epsilon=10^{-3}$ and use $\alpha=1.25$, selected through the sensitivity analysis in Section~\ref{sec:ablation}. Armijo uses up to 30 trials with $(\eta_0,\beta,c)=(1,0.5,10^{-4})$ and $(\tau_x,\tau_g,\tau_m)=(10^{-5},10^{-3},10^{-2})$.

\paragraph{Environment.} Windows 11, Intel Core i9-14900HX (24 cores, 32 threads), RTX 4080 Laptop GPU (12 GB), Python 3.12.6, PyTorch 2.7.1 and CUDA 11.8.

\paragraph{Metrics.} Basin ARI compares endpoint partitions with the analytical-score partition; class ARI compares clusters with labels or annotations (ARI: adjusted Rand index). We also report group count $\hat K$, exact count recovery, coverage and stationarity. Unassigned points enter ARI but not $\hat K$.

\subsection{Score Estimation and Basin Recovery}
\label{sec:gradient_modal_recovery}
\label{sec:geometric_fidelity}

To assess whether score accuracy predicts basin recovery, we compare estimated and analytical
fields across dimensions.
\paragraph{Data.}
A Gaussian mixture with means $(0,2),(-2,-2),(2,-2)$,
identity covariances and weights $(0.4,0.3,0.3)$
is augmented with independent standard Gaussian
features (Noise).
An orthogonal rotation distributes the cluster
information across coordinates (Informative).
The informative subspace remains two-dimensional.
For $d\in\{2,10,20,30,40,50\}$, each of 100 seeds
generates 5,000 training and 500 independent test points.

\paragraph{Score accuracy.} Motivated by the squared-error criterion of score matching \cite{hyvarinen2005estimation}, we measure
\begin{equation}
E=\frac{\|G-G^*\|_F}{\|G^*\|_F},
\label{eq:score_error}
\end{equation}
where $G,G^*\in\mathbb R^{500\times d}$ contain estimated and analytical scores, and $\|\cdot\|_F$ is the Frobenius norm.

\paragraph{Basin recovery.} To separate estimation from transport effects, all fields use identical test points, fourth-order Runge--Kutta (RK4; 800 steps of 0.05), and grouping tolerance $10^{-2}$, including the analytical-score field. We also test 400 steps of 0.1 and 1,600 steps of 0.05 to distinguish step-size from horizon effects. Stationarity requires endpoint score norm at most $10^{-3}$.

\begin{table}[!t]
\centering
\caption{Mean relative score error ($E$) and basin ARI
over 100 seeds. Lower $E$ and higher basin ARI are preferred; best values are highlighted independently.}
\label{tab:gradient_basin_recovery}
\scriptsize
\setlength{\tabcolsep}{2.5pt}
\renewcommand{\arraystretch}{1.0}
\begin{tabular*}{\linewidth}
{@{\extracolsep{\fill}}ccccccc@{}}
\toprule
& \multicolumn{3}{c}{Noise features}
& \multicolumn{3}{c}{Informative features}\\
\cmidrule(lr){2-4}
\cmidrule(lr){5-7}
$d$ & KDE & LSLDG & DGGC & KDE & LSLDG & DGGC\\
& $E$/ARI & $E$/ARI & $E$/ARI
& $E$/ARI & $E$/ARI & $E$/ARI\\
\midrule
2
& 0.279/0.982
& 0.292/0.988
& \textbf{0.158}/\textbf{0.990}
& 0.279/0.982
& 0.293/0.987
& \textbf{0.159}/\textbf{0.991}\\
10
& 0.467/0.861
& \textbf{0.184}/0.972
& 0.242/\textbf{0.979}
& 0.467/0.861
& 0.273/0.656
& \textbf{0.258}/\textbf{0.981}\\
20
& 0.558/0.004
& \textbf{0.184}/0.587
& 0.356/\textbf{0.968}
& 0.558/0.004
& \textbf{0.243}/0.000
& 0.383/\textbf{0.965}\\
30
& 0.581/0.003
& \textbf{0.176}/0.045
& 0.422/\textbf{0.932}
& 0.581/0.003
& \textbf{0.215}/0.000
& 0.450/\textbf{0.803}\\
40
& 0.606/0.003
& \textbf{0.165}/0.000
& 0.521/\textbf{0.417}
& 0.606/0.003
& \textbf{0.200}/0.000
& 0.637/\textbf{0.596}\\
50
& 0.616/0.003
& \textbf{0.156}/0.000
& 0.694/\textbf{0.174}
& 0.616/0.003
& \textbf{0.189}/0.000
& 0.750/\textbf{0.526}\\
\bottomrule
\end{tabular*}
\end{table}

\paragraph{Results.} DGGC achieves the highest mean basin ARI in all 12 settings (Table~\ref{tab:gradient_basin_recovery}), whereas LSLDG minimizes $E$ in nine. At $d=30$ in Noise, DGGC reaches ARI 0.932 versus 0.003 (KDE) and 0.045 (LSLDG). At $d=20$ under rotation, LSLDG has lower error (0.243 vs.\ 0.383) but returns one group; DGGC recovers three in all runs (ARI 0.965). Longer integration does not resolve baseline collapse or fragmentation despite near-complete stationarity. DGGC also degrades at $d=50$ (ARI 0.174/0.526 in Noise/Informative); extending transport in Informative raises stationarity from 71.98\% to 97.38\% and reduces mean group count from 21.03 to 4.46. 

\paragraph{Geometric analysis.}
\label{sec:understanding_basin_recovery}
To explain why global error can misrepresent basin fidelity, consider aligned coordinates: $p(u,v)=p_U(u)\phi(v)$, with $u\in\mathbb R^2$ informative and $\phi$ standard Gaussian. The population flow satisfies $\dot u=\nabla_u\log p_U(u)$ and $\dot v=-v$; its basin membership depends only on $u$, although estimated fields may couple both subspaces. At $d=20$, let $P$ project orthogonally onto the span of centered component means. Restricting Eq.~\eqref{eq:score_error} to each subspace gives
\begin{equation}
E_\parallel=\frac{\|(G-G^*)P\|_F}{\|G^*P\|_F},\qquad
E_\perp=\frac{\|(G-G^*)(I-P)\|_F}{\|G^*(I-P)\|_F}.
\end{equation}
For each run, orthogonality gives $E^2=wE_\parallel^2+(1-w)E_\perp^2$, with $w=\|G^*P\|_F^2/\|G^*\|_F^2$. Thus, global error weights subspaces by analytical score energy rather than their relevance to basin membership. We report mean cosine similarity $\mathrm{Cos}_\parallel$ between projected scores. Population means are used only to define this diagnostic subspace.

\begin{table}[!t]
\centering
\caption{Score accuracy in informative and
nuisance directions at $d=20$ over 100 seeds. Lower errors and higher cosine similarity and ARI are preferred.}
\label{tab:geometric_analysis}
\scriptsize
\setlength{\tabcolsep}{3pt}
\begin{tabular*}{\linewidth}
{@{\extracolsep{\fill}}lcccccc@{}}
\toprule
& \multicolumn{3}{c}{Noise features}
& \multicolumn{3}{c}{Informative features}\\
\cmidrule(lr){2-4}
\cmidrule(lr){5-7}
Metric & KDE & LSLDG & DGGC
       & KDE & LSLDG & DGGC\\
\midrule
$E_{\parallel}$
& 0.662 & 0.613 & \textbf{0.557}
& 0.662 & 0.766 & \textbf{0.577}\\
$E_{\perp}$
& 0.548 & \textbf{0.055} & 0.331
& 0.548 & \textbf{0.109} & 0.361\\
$\mathrm{Cos}_{\parallel}$
& 0.663 & 0.642 & \textbf{0.843}
& 0.663 & 0.391 & \textbf{0.827}\\
Basin ARI
& 0.004 & 0.587 & \textbf{0.968}
& 0.004 & 0.000 & \textbf{0.965}\\
\bottomrule
\end{tabular*}
\end{table}

Table~\ref{tab:geometric_analysis} shows that
LSLDG has lower nuisance-direction errors, whereas
DGGC has lower informative-direction errors and
higher projected cosine similarity.
In the studied mixture, directional accuracy
is more consistent with basin recovery than
global error.

\subsection{Ablation and Sensitivity Analysis}
\label{sec:ablation}

\paragraph{Score components.}
To understand DGGC's basin recovery, we isolate
$\nabla\log q$, $\nabla f_\theta$ and their sum
at $d=20$, using the same fitted model, test points
and RK4 protocol over 100 seeds, without retraining.

\begin{table}[!t]
\centering
\caption{Ablation study at $d=20$ over 100 seeds.
Basin ARI (mean $\pm$ standard deviation) and
mean group count after 800 iterations.}
\label{tab:ablation}
\scriptsize
\setlength{\tabcolsep}{3pt}
\renewcommand{\arraystretch}{1.0}
\begin{tabular*}{\linewidth}
{@{\extracolsep{\fill}}lcccc@{}}
\toprule
& \multicolumn{2}{c}{Noise features}
& \multicolumn{2}{c}{Informative features}\\
\cmidrule(lr){2-3}
\cmidrule(lr){4-5}
Variant
& Basin ARI & $\hat{K}$
& Basin ARI & $\hat{K}$\\
\midrule
Reference only
& $0.117\pm0.013$ & 50.0
& $0.000\pm0.000$ & 1.0\\
Correction only
& $0.946\pm0.044$ & 3.4
& $0.944\pm0.047$ & 3.6\\
Full DGGC
& $\mathbf{0.968}\pm0.016$ & 3.0
& $\mathbf{0.965}\pm0.016$ & 3.0\\
\bottomrule
\end{tabular*}
\end{table}

The correction captures most modal structure (basin ARI $>0.94$); restoring the reference improves ARI by about 0.02, reduces its standard deviation by 64--66\%, and yields three groups on average (Table~\ref{tab:ablation}). The unimodal reference alone yields 50 groups in Noise under finite transport.

\paragraph{Sensitivity and reference selection.}
To examine reference dispersion and numerical sensitivity, at $d\in\{20,50\}$ (100 seeds), full-batch Adam in FP32 fits each $\alpha\in\{1,1.25,1.5,2,3\}$ on the same 5,000 training points with identical initialization per seed. Armijo in FP64 transports 500 separately generated calibration points; the oracle uses 1,600 RK4 steps (0.05), verifying three groups and stationarity. Around $(\alpha,\tau_m,T_{\max})=(1.5,0.01,200)$, we vary one factor at a time: $\tau_m\in\{0.001,0.005,0.01,0.05,0.1\}$ has little effect, whereas increasing $T_{\max}\in\{50,100,200,400,800\}$ improves stationarity but not necessarily ARI. At $d=50$, reducing $\alpha$ from 1.5 to 1.25 raises basin ARI from 0.195 to 0.917 (Noise) and 0.589 to 0.937 (Informative). Among the tested dispersions, $\alpha=1.25$ gives the highest mean basin ARI in the four calibration settings (0.917--0.967) and is retained as the default.

\subsection{Clustering Performance}
\label{sec:clustering_performance}

We next assess class recovery under native
clustering procedures, varying dimension,
cluster geometry and data type.

\begin{figure}[!t]
    \centering
    \includegraphics[width=0.78\linewidth]
    {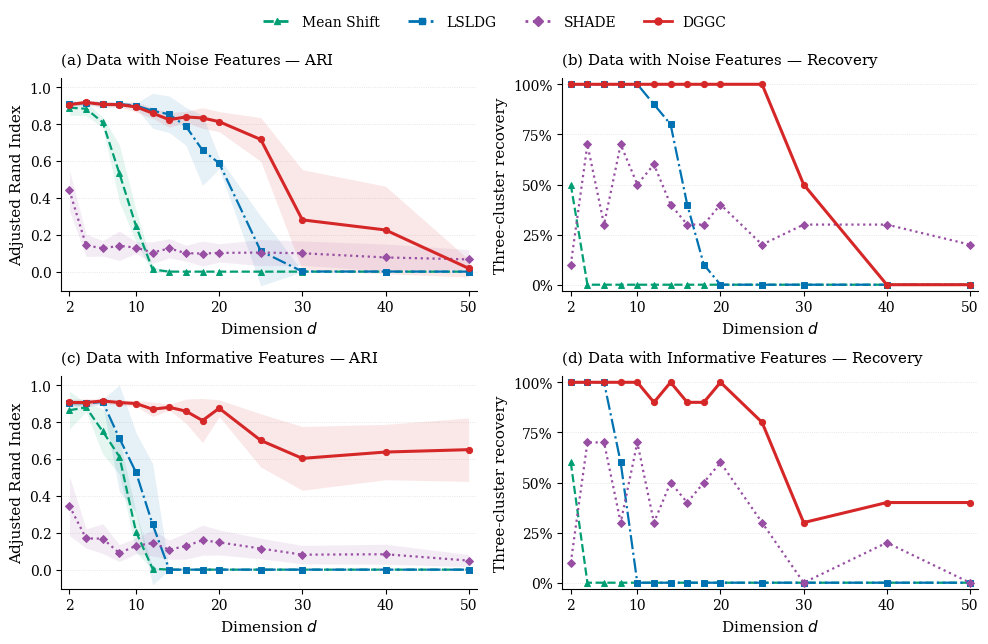}
    \caption{Clustering performance across dimensions
for data with noise features (top) and informative
features (bottom), using 5,000 observations over
100 seeds per setting. Class ARI (mean and standard
deviation) and percentage of runs recovering
exactly three clusters are reported.}
    \label{fig:dimensional_robustness}
\end{figure}

\paragraph{Dimensionality.}
We evaluate clustering performance across dimensions
using 5,000 observations per run and 100 seeds
per setting.
Figure~\ref{fig:dimensional_robustness} shows
that DGGC recovers exactly three groups in every
Noise run up to $d=25$. At $d=50$ in Informative,
its mean class ARI remains above 0.6, while
Mean Shift and LSLDG approach zero.
Recovery deteriorates at larger dimensions in Noise.

\paragraph{Cluster geometries.} To assess sensitivity to cluster shape and density, we test six geometries with 5,000 points in five dimensions, a fixed rotation and 100 seeds. Transport-based methods use at most 200 iterations and grouping tolerance $10^{-2}$.

\begin{table}[!t]
\centering
\caption{Clustering performance across six synthetic
geometries ($N=5{,}000$, $d=5$) over 100 seeds.
Each entry reports ARI (mean $\pm$ standard deviation)
and the mean number of clusters in parentheses.}
\label{tab:geometry_comparison}
\scriptsize
\setlength{\tabcolsep}{1pt}
\renewcommand{\arraystretch}{1.0}
\begin{tabular*}{\linewidth}
{@{\extracolsep{\fill}}lcccc@{}}
\toprule
Dataset & Mean Shift & LSLDG & SHADE & DGGC\\
\midrule
Isotropic
& $0.881\pm0.010$\,$(61.2)$
& $0.896\pm0.008$\,$(3.0)$
& $0.102\pm0.041$\,$(3.6)$
& $\mathbf{0.899}\pm0.010$\,$(3.0)$\\

Varied densities
& $0.809\pm0.020$\,$(133.0)$
& $0.741\pm0.033$\,$(3.0)$
& $0.397\pm0.062$\,$(3.6)$
& $\mathbf{0.882}\pm0.008$\,$(3.0)$\\

Anisotropic
& $\mathbf{0.872}\pm0.052$\,$(83.5)$
& $0.762\pm0.015$\,$(3.0)$
& $0.115\pm0.041$\,$(3.1)$
& $0.779\pm0.022$\,$(3.0)$\\

Imbalanced
& $0.884\pm0.008$\,$(60.5)$
& $0.675\pm0.113$\,$(2.4)$
& $0.083\pm0.034$\,$(3.1)$
& $\mathbf{0.902}\pm0.009$\,$(3.0)$\\
\midrule
Two moons
& $0.451\pm0.171$\,$(230.8)$
& $\mathbf{0.896}\pm0.013$\,$(2.0)$
& $0.842\pm0.050$\,$(2.0)$
& $0.428\pm0.096$\,$(2.7)$\\

Concentric circles
& $\mathbf{0.126}\pm0.028$\,$(209.6)$
& $0.000\pm0.000$\,$(70.7)$
& $0.009\pm0.005$\,$(2.8)$
& $0.000\pm0.000$\,$(11.2)$\\
\bottomrule
\end{tabular*}
\end{table}

\begin{figure}[!t]
    \centering
    \includegraphics[width=0.90\linewidth]{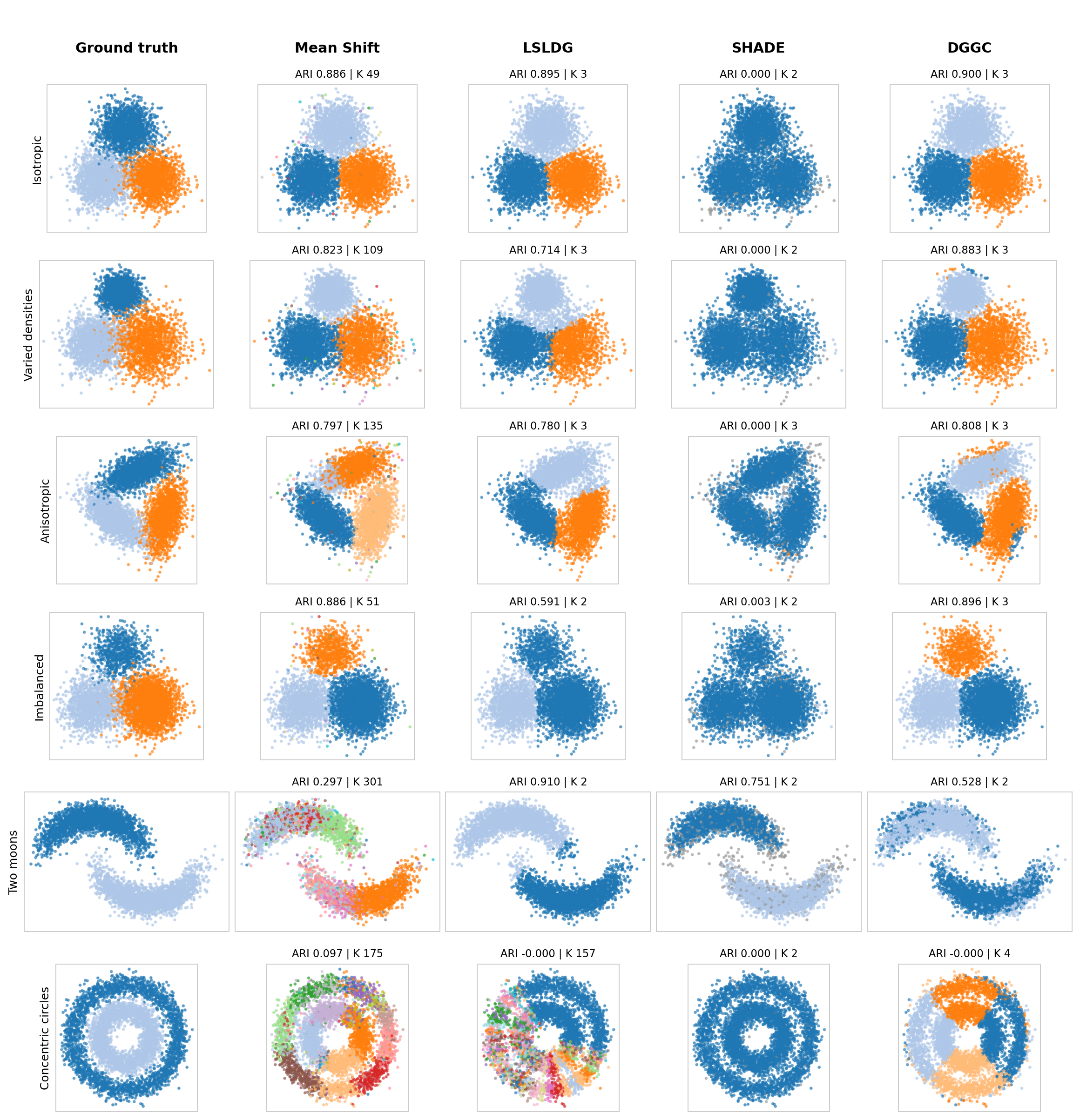}
    \caption{Illustrative clustering results across six
synthetic geometries. Clustering is performed in
five dimensions, with PCA used only for 2D
visualization. Panel ARI and $\hat{K}$ correspond
to individual runs rather than the averages in
Table~\ref{tab:geometry_comparison}.}
    \label{fig:synthetic_qualitative}
\end{figure}

DGGC achieves the highest mean ARI on three of four Gaussian geometries, averaging three groups on all four (Table~\ref{tab:geometry_comparison}). Mean Shift leads on anisotropic data but averages 83.5 groups. LSLDG and SHADE outperform DGGC on moons; all struggle on circles. Figure~\ref{fig:synthetic_qualitative} illustrates fragmentation and mismatches with class geometry.

\paragraph{Real data.} To assess applicability beyond synthetic distributions, we sample 5,000 observations without replacement per tabular or text dataset and use the first ten BSDS500 test images in filename order, resized to $81\times121$ (or transposed). Tabular features and pixel RGB with normalized
spatial coordinates are standardized.
Text representations use frozen, $\ell_2$-normalized
BGE-small-en-v1.5 embeddings ($d=384$), without
further preprocessing or dimensionality reduction. For BSDS500, Mean Shift and LSLDG use separate color and spatial bandwidths in $\{0.1,0.2,0.4,0.8,1.6\}$; LSLDG uses an $11\times16$ spatial center grid and regularizers $\{0.01,0.1,1\}$. One run per dataset or image is reported.

\begin{table}[!t]
\centering
\caption{ARI on real-world datasets using one run per
dataset or image. BSDS500 results are averaged across
human annotations and then across ten images ($N$ pixels per image).}
\label{tab:real_world}
\scriptsize
\setlength{\tabcolsep}{3pt}
\begin{tabular*}{\linewidth}
{@{\extracolsep{\fill}}lrrcccc@{}}
\toprule
Dataset & $N$ & $d$ & Mean Shift & LSLDG & SHADE & DGGC\\
\midrule
HTRU2
& 5000 & 8
& 0.019 & 0.000 & 0.061 & \textbf{0.495}\\
Pendigits
& 5000 & 16
& 0.001 & \textbf{0.336} & 0.000 & 0.166\\
BSDS500
& 9801 & 5
& 0.040 & 0.121 & 0.042 & \textbf{0.310}\\
\midrule
20NG
& 5000 & 384
& 0.000 & 0.000 & 0.000 & \textbf{0.063}\\
AG News
& 5000 & 384
& 0.000 & 0.000 & 0.000 & \textbf{0.424}\\
\bottomrule
\end{tabular*}
\end{table}
DGGC achieves the highest observed ARI on four of
the five benchmarks (Table~\ref{tab:real_world}),
including AG News ($d=384$, ARI 0.424).
LSLDG performs better on Pendigits, while DGGC's
low ARI on 20NG (0.063) highlights its limitations
on complex text representations.
These single-run results remain preliminary.

\subsection{Reusability of the Learned Clustering Model}
\label{sec:reusability}

Beyond partition recovery, we assess how the
learned model generalizes across training sizes
and dimensions. For Noise and Informative ($d\in\{2,20,50\}$), DGGC is fitted on nested fractions
$\rho\in\{0.10,0.25,0.50,0.80,1\}$
of a 5,000-point training pool over 100 seeds.
The frozen potential transports 1,000 independent
test points (at most 200 iterations), assigning
endpoints to their nearest training representative.
Coverage measures the fraction within $\tau_m$
of that representative.

\begin{table}[!t]
\centering
\caption{Out-of-sample basin ARI (mean $\pm$
standard deviation over 100 runs) versus
training fraction.}
\label{tab:reusability}
\scriptsize
\setlength{\tabcolsep}{1pt}
\renewcommand{\arraystretch}{1.0}
\begin{tabular*}{\linewidth}
{@{\extracolsep{\fill}}clccccc@{}}
\toprule
$d$ & Setting & 10\% & 25\% & 50\% & 80\% & 100\% \\
\midrule
2 & Noise
& $0.9779\pm0.0098$
& $0.9881\pm0.0104$
& $0.9901\pm0.0065$
& $0.9930\pm0.0049$
& $0.9917\pm0.0066$ \\

2 & Informative
& $0.9746\pm0.0138$
& $0.9885\pm0.0078$
& $0.9907\pm0.0037$
& $0.9929\pm0.0026$
& $0.9925\pm0.0017$ \\

20 & Noise
& $0.8596\pm0.0701$
& $0.9640\pm0.0086$
& $0.9691\pm0.0127$
& $0.9768\pm0.0075$
& $0.9342\pm0.1010$ \\

20 & Informative
& $0.9386\pm0.0085$
& $0.9540\pm0.0130$
& $0.9697\pm0.0145$
& $0.9763\pm0.0034$
& $0.9748\pm0.0049$ \\

50 & Noise
& $0.1124\pm0.1564$
& $0.0839\pm0.0974$
& $0.1850\pm0.2568$
& $0.7009\pm0.2372$
& $0.8015\pm0.0948$ \\

50 & Informative
& $0.4062\pm0.2598$
& $0.6558\pm0.1995$
& $0.4914\pm0.3390$
& $0.6985\pm0.1784$
& $0.7230\pm0.1935$ \\
\bottomrule
\end{tabular*}
\end{table}

At $d=2$, fitting on 10\% of the pool yields basin ARI above 0.97. At $d=20$, 25\% yields basin ARI 0.964/0.954 and class ARI 0.925/0.921 (Noise/Informative), with full coverage and three training representatives in all runs. At $d=50$, recovery improves overall with training size, but intermediate results are non-monotonic (Table~\ref{tab:reusability}). High coverage alone does not ensure fidelity: at $d=50$ (Noise, $\rho=0.5$), 99.98\% coverage and 94.66\% stationarity coexist with basin ARI 0.185. Reuse thus avoids refitting, but its fidelity depends on dimension and training size.

\subsection{Computational Complexity and Runtime}
\label{sec:computational_efficiency}

To quantify the cost of model reuse, we distinguish initial construction from subsequent inference.

\begin{table}[!t]
\centering
\caption{Median end-to-end runtime (seconds)
over 100 seeds, including hyperparameter selection
where applicable, model fitting, and the respective
clustering or diagnostic transport procedures.}
\label{tab:runtime_validation}
\scriptsize
\setlength{\tabcolsep}{2.5pt}
\begin{tabular*}{\linewidth}
{@{\extracolsep{\fill}}crrrrrrrr@{}}
\toprule
& \multicolumn{4}{c}{Noise features}
& \multicolumn{4}{c}{Informative features}\\
\cmidrule(lr){2-5}
\cmidrule(lr){6-9}
$d$ & KDE & LSLDG & SHADE & DGGC
& KDE & LSLDG & SHADE & DGGC\\
\midrule
2
& 34.27 & 9.14 & 4.94 & 8.44
& 28.76 & 7.02 & 5.80 & 6.41\\
10
& 33.84 & 15.21 & 5.35 & 8.36
& 29.04 & 12.68 & 6.10 & 6.59\\
20
& 30.40 & 18.54 & 13.61 & 6.91
& 30.75 & 19.66 & 6.07 & 6.88\\
30
& 31.09 & 30.74 & 8.66 & 7.14
& 31.36 & 28.11 & 16.81 & 7.02\\
40
& 38.73 & 34.87 & 8.52 & 7.20
& 38.80 & 39.16 & 6.49 & 7.18\\
50
& 40.64 & 36.97 & 6.35 & 7.46
& 62.03 & 164.78 & 6.27 & 16.49\\
\bottomrule
\end{tabular*}
\end{table}
\paragraph{Complexity.}
Let $n,m,d,h,L$ denote training size, inference
size, dimension, hidden width and epochs.
With $W=\Theta(dh+h^2+h)$ parameters, potential
and score evaluation cost $O(W+d)$, and potential
fitting costs $O(nd+Ln(W+d))$ for a bounded
reference-to-data ratio, excluding model selection.
For $T$ transport steps, $B$ backtracking trials
and $K$ stored representatives, inference costs
\begin{equation}
O\bigl(mT(B+1)(W+d)+mKd\bigr).
\end{equation}
Inference is linear in $m$ for fixed architecture,
budgets and $K$, without revisiting training data.
Initial endpoint grouping may be quadratic in $n$.
RK4 transport costs $O(mT(W+d))$ before grouping.
Storage is $O(W+d+Kd)$ including representatives.
Direct isotropic KDE requires $O(nd)$ per score
evaluation and for storage, versus $O(rd)$ for
fixed-basis LSLDG with $r$ centers and diagonal
or isotropic bandwidths.
DGGC's initial model construction cost $C_0$,
including fitting, training transport and grouping,
amortizes to $C_0/(Jm)$ per point over $J$ equal
inference batches.
\paragraph{Runtime and storage.}
Median end-to-end runtimes
are 3.8--5.4 times as large for KDE and 1.1--10.0
for LSLDG relative to DGGC
(Table~\ref{tab:runtime_validation});
native SHADE is faster in several settings.
Across training fractions, the stored potential
and representatives occupy approximately 66.5,
75.9 and 91.4--91.8 KiB at $d=2,20,50$, respectively.
Median batch inference time per point (Noise/Informative)
is 4.133/2.418 ms at $d=20$, $\rho=0.25$,
and 5.480/4.180 ms at $d=50$, $\rho=1$.
These inference measurements characterize DGGC alone.

%% file: references.bib
@article{chacon2015population,
  author  = {Chac{\'o}n, Jos{\'e} E.},
  title   = {A Population Background for Nonparametric Density-Based Clustering},
  journal = {Statistical Science},
  volume  = {30},
  number  = {4},
  pages   = {518--532},
  year    = {2015},
  doi     = {10.1214/15-STS526}
}

@article{comaniciu2002mean,
  author  = {Comaniciu, Dorin and Meer, Peter},
  title   = {Mean Shift: A Robust Approach toward Feature Space Analysis},
  journal = {IEEE Transactions on Pattern Analysis and Machine Intelligence},
  volume  = {24},
  number  = {5},
  pages   = {603--619},
  year    = {2002},
  doi     = {10.1109/34.1000236}
}

@inproceedings{hinneburg1998efficient,
  author    = {Hinneburg, Alexander and Keim, Daniel A.},
  title     = {An Efficient Approach to Clustering in Large Multimedia Databases with Noise},
  booktitle = {Proceedings of the Fourth International Conference on Knowledge Discovery and Data Mining},
  year      = {1998}
}

@inproceedings{jiang2018quickshift,
  author    = {Jiang, Heinrich and Jang, Jennifer and Kpotufe, Samory},
  title     = {Quickshift++: Provably Good Initializations for Sample-Based Mean Shift},
  booktitle = {Proceedings of the 35th International Conference on Machine Learning},
  volume    = {80},
  pages     = {2294--2303},
  year      = {2018}
}

@inproceedings{sasaki2014clustering,
  author    = {Sasaki, Hiroaki and Hyv{\"a}rinen, Aapo and Sugiyama, Masashi},
  title     = {Clustering via Mode Seeking by Direct Estimation of the Gradient of a Log-Density},
  booktitle = {Machine Learning and Knowledge Discovery in Databases},
  series    = {Lecture Notes in Computer Science},
  pages     = {19--34},
  year      = {2014},
  publisher = {Springer},
  doi       = {10.1007/978-3-662-44845-8_2}
}

@inproceedings{gutmann2010noise,
  author    = {Gutmann, Michael and Hyv{\"a}rinen, Aapo},
  title     = {Noise-Contrastive Estimation: A New Estimation Principle for Unnormalized Statistical Models},
  booktitle = {Proceedings of AISTATS},
  series    = {Proceedings of Machine Learning Research},
  volume    = {9},
  pages     = {297--304},
  year      = {2010}
}

@inproceedings{ma2025tango,
  author    = {Ma, H. and Long, Z. and Meng, H.},
  title     = {{TANGO}: Clustering with Typicality-Aware Nonlocal Mode-Seeking and Graph-Cut Optimization},
  booktitle = {Proceedings of the 42nd International Conference on Machine Learning},
  series    = {Proceedings of Machine Learning Research},
  volume    = {267},
  pages     = {42062--42080},
  year      = {2025}
}

@article{hyvarinen2005estimation,
  author  = {Hyv{\"a}rinen, Aapo},
  title   = {Estimation of Non-Normalized Statistical Models by Score Matching},
  journal = {Journal of Machine Learning Research},
  volume  = {6},
  pages   = {695--709},
  year    = {2005}
}

@article{vincent2011connection,
  author  = {Vincent, Pascal},
  title   = {A Connection Between Score Matching and Denoising Autoencoders},
  journal = {Neural Computation},
  volume  = {23},
  number  = {7},
  pages   = {1661--1674},
  year    = {2011},
  doi     = {10.1162/NECO_a_00142}
}

@inproceedings{song2019generative,
  author    = {Song, Yang and Ermon, Stefano},
  title     = {Generative Modeling by Estimating Gradients of the Data Distribution},
  booktitle = {Advances in Neural Information Processing Systems},
  volume    = {32},
  year      = {2019}
}

@inproceedings{xie2016dec,
  author    = {Xie, Junyuan and Girshick, Ross and Farhadi, Ali},
  title     = {Unsupervised Deep Embedding for Clustering Analysis},
  booktitle = {Proceedings of the 33rd International Conference on Machine Learning},
  pages     = {478--487},
  year      = {2016},
  publisher = {PMLR}
}

@inproceedings{guo2017idec,
  author    = {Guo, Xifeng and Gao, Long and Liu, Xinwang and Yin, Jianping},
  title     = {Improved Deep Embedded Clustering with Local Structure Preservation},
  booktitle = {Proceedings of the 26th International Joint Conference on Artificial Intelligence},
  pages     = {1753--1759},
  year      = {2017},
  doi       = {10.24963/ijcai.2017/243}
}

@inproceedings{caron2018deepcluster,
  author    = {Caron, Mathilde and Bojanowski, Piotr and Joulin, Armand and Douze, Matthijs},
  title     = {Deep Clustering for Unsupervised Learning of Visual Features},
  booktitle = {Proceedings of the European Conference on Computer Vision},
  pages     = {132--149},
  year      = {2018},
  doi       = {10.1007/978-3-030-01264-9_9}
}

@inproceedings{beer2024shade,
  author    = {Beer, A. and Weber, P. and Miklautz, L. and Leiber, C. and Durani, W. and B{\"o}hm, C. and Plant, C.},
  title     = {{SHADE}: Deep Density-Based Clustering},
  booktitle = {2024 IEEE International Conference on Data Mining},
  year      = {2024},
  doi       = {10.1109/ICDM59182.2024.00075}
}

@article{zhang2025msnet,
  author  = {Zhang, B. and Yu, Z. and Wang, J. and {\.{Z}}elaszczyk, M. and Zhang, Y. and Ma{\'n}dziuk, J. and Zhang, C. and Pedrycz, W.},
  title   = {Interpretable Inverse Iteration Mean Shift Networks for Clustering Tasks},
  journal = {Neural Networks},
  volume  = {189},
  pages   = {107528},
  year    = {2025},
  doi     = {10.1016/j.neunet.2025.107528}
}

@article{beer2025disco,
  author  = {Beer, Anna and Krieger, Lena and Weber, Pascal and Ritzert, Martin and Assent, Ira and Plant, Claudia},
  title   = {Internal Evaluation of Density-Based Clusterings with Noise},
  journal = {arXiv preprint arXiv:2503.00127},
  year    = {2025}
}
